\documentclass[11pt,letterpaper]{article}

\usepackage[T1]{fontenc}
\usepackage{lmodern}
\usepackage[margin=1in]{geometry}
\usepackage{amsmath,amssymb,amsthm}
\usepackage{microtype}
\usepackage{booktabs}
\usepackage[round,authoryear]{natbib}
\usepackage{xcolor}
\usepackage{adjustbox}
\usepackage{placeins}
\usepackage{hyperref}
\hypersetup{
  colorlinks=true,
  linkcolor=blue,
  citecolor=blue,
  urlcolor=blue,
  pdftitle={Minimax Regret in Extensive-Form Games with Unknown Trees},
  pdfauthor={Yuheng Zhang}
}
\newtheorem{theorem}{Theorem}
\newtheorem{lemma}[theorem]{Lemma}
\newtheorem{corollary}[theorem]{Corollary}
\newtheorem{proposition}[theorem]{Proposition}

\newcounter{algorithm}
\newenvironment{algobox}[1]{%
  \begin{figure}[!t]
  \refstepcounter{algorithm}%
  \begin{adjustbox}{max totalsize={\textwidth}{0.92\textheight},center}
  \begin{minipage}{\textwidth}
  \small
  \setlength{\abovedisplayskip}{3pt}
  \setlength{\belowdisplayskip}{3pt}
  \setlength{\abovedisplayshortskip}{3pt}
  \setlength{\belowdisplayshortskip}{3pt}
  \setlength{\parindent}{0pt}
  \hrule\smallskip
  \textbf{Algorithm \thealgorithm. #1}\par\smallskip
  \hrule\smallskip
}{%
  \par\smallskip\hrule
  \end{minipage}
  \end{adjustbox}
  \end{figure}
}

\newcommand{\Gap}{\operatorname{Gap}}
\newcommand{\Unif}{\operatorname{Unif}}
\newcommand{\KL}{\operatorname{KL}}
\newcommand{\E}{\mathbb E}
\newcommand{\Prb}{\mathbb P}
\newcommand{\Q}{\mathcal Q}
\newcommand{\X}{\mathcal X}
\newcommand{\A}{\mathcal A}
\newcommand{\Pa}{\operatorname{pa}}
\newcommand{\Ch}{\operatorname{ch}}
\newcommand{\eps}{\epsilon}
\newcommand{\ind}{\mathbf 1}
\newcommand{\hP}{\widehat P}
\newcommand{\hg}{\widehat g}
\newcommand{\Oh}{\mathcal O}
\newcommand{\toh}{\widetilde{\mathcal O}}
\newcommand{\ip}[2]{\langle #1,#2\rangle}
\newcommand{\cost}{\mathcal C}
\newcommand{\dlambda}{\Delta\lambda}
\newcommand{\dv}{\Delta V}

\title{Minimax Regret in Extensive-Form Games with Unknown Trees}

\author{Yuheng Zhang\\
University of Illinois Urbana-Champaign\\
\texttt{yuhengz2@illinois.edu}}
\date{}

\begin{document}

\maketitle

\begin{abstract}
We study regret minimization in extensive-form games with perfect recall
and trajectory feedback. The player learns its information sets and
available actions only as it encounters them. For games with $H$ stages,
$d$ information set and action pairs, and losses in $[0,1]$ at each
stage, we develop an algorithm for $T$ episodes of play that achieves
$\toh(\sqrt{HdT})$ regret against adaptive opponents with high probability.
This improves the regret bound of Adaptive FTRL by a factor of $\sqrt H$
and matches the minimax lower bound for general action sets up to
logarithmic factors. The algorithm requires no prior knowledge of the
tree or its size and updates only the nodes on the sampled trajectory.
Our main idea is to use empirical action frequencies to regularize the
policy as the tree is revealed. Averaging these frequencies over time
allows us to control the regularization cost along an entire path even
when the weights at different nodes increase in different episodes.
\end{abstract}

\section{Introduction}

In a two-player zero-sum extensive-form game, each player makes a
sequence of decisions based on partial observations of the state.
One approach to learning a Nash equilibrium is to minimize external
regret in repeated play. If each player's regret against its best fixed
strategy is sublinear, the average realization plans converge to the
set of Nash equilibria.

We study this problem under trajectory feedback. In each of $T$
episodes, a player observes its information set and legal actions at
each of $H$ stages, selects an action, and observes a loss in $[0,1]$.
Both players have perfect recall. Let $d_X$ and $d_Y$ denote the numbers
of information set and action pairs for the first and second players,
respectively. The number of actions may vary across information sets
and can be as small as one. We write $R_T^X$ for the first player's
external regret and $\eps>0$ for the target duality gap.
Throughout, $\toh$ suppresses logarithmic factors.

The feedback from one episode reveals only one path in the player's
information set tree. Even after observing a successor of an action,
the player may be unaware of other successors that can arise under
different opponent actions or state transitions. This limits the use of
exploration policies that allocate probability according to the sizes
of the subtrees below each action.

\begin{table}[!t]
\centering
\small
\setlength{\tabcolsep}{4pt}
\renewcommand{\arraystretch}{1.2}
\caption{High-probability bounds under trajectory feedback. Only the
first row assumes a fixed number of actions per information set for
each player. The lower bounds are stated for $d_X,d_Y\ge 2H$,
sufficiently large $T$, and sufficiently small $\eps$.}
\label{tab:rates}
\smallskip
\begin{tabular*}{\linewidth}{@{\extracolsep{\fill}}lccc@{}}
\toprule
Algorithm & Requires tree & Regret $R_T^X$ & Episodes for duality gap $\le\eps$ \\
\midrule
Balanced OMD \citep{bai} & Yes
 & $\toh(\sqrt{H^3d_X T})$ & $\toh(H^3(d_X+d_Y)/\eps^2)$ \\
\addlinespace
Balanced FTRL \citep{fiegel} & Yes
 & $\toh(\sqrt{Hd_X T})$ & $\toh(H(d_X+d_Y)/\eps^2)$ \\
\midrule
Adaptive FTRL \citep{fiegel} & No
 & $\toh(H\sqrt{d_X T})$ & $\toh(H^2(d_X+d_Y)/\eps^2)$ \\
\addlinespace
This work & No
 & $\toh(\sqrt{Hd_X T})$ & $\toh(H(d_X+d_Y)/\eps^2)$ \\
\midrule
Lower bound \citep{fiegel} & ---
 & $\Omega(\sqrt{Hd_X T})$ & $\Omega(H(d_X+d_Y)/\eps^2)$ \\
\bottomrule
\end{tabular*}
\end{table}

When the player knows its own information set tree, Balanced Online
Mirror Descent (Balanced OMD) \citep{bai} uses descendant counts to
construct exploration policies. Balanced Follow the Regularized Leader
(Balanced FTRL) uses a balanced transition
kernel computed from the tree and achieves $\toh(\sqrt{Hd_X T})$ regret
for the first player \citep[Theorem~4.1]{fiegel}. For $d_X\ge2H$ and
$T\ge\lfloor d_X/H\rfloor$,
this rate matches the lower bound at fixed confidence up to logarithmic
factors \citep[Theorem~C.1]{fiegel}.

For an unknown tree, IXOMD \citep{kozuno} updates the policy using
only the visited information sets. Adaptive FTRL \citep{fiegel}
estimates the reach probabilities induced by the opponent's policy
and the environment dynamics. Its $\toh(H\sqrt{d_X T})$ regret bound
exceeds that of Balanced FTRL by a factor of $\sqrt H$ up to logarithmic
factors.

In self-play, this gap translates into an extra factor of $H$ in the
sample complexity of learning a Nash equilibrium. Motivated by the
open problem of removing this factor for Adaptive FTRL
\citep[Section~7]{fiegel}, we ask a more general question.

\begin{center}
\begin{minipage}{.9\linewidth}
\centering\itshape
Can we obtain the minimax regret rate without prior knowledge of the tree?
\end{minipage}
\end{center}

\paragraph{Our results.}
We develop an FTRL algorithm that matches the minimax regret rate
for general action sets up to logarithmic factors.
It learns both the regularization weights and the reference policies
from the sampled trajectories.
For any episode budget $T$ and failure probability $\delta\in(0,1)$,
Theorem~\ref{thm:upper} guarantees
\[
 R_T^X\le 24\sqrt{Hd_X T}\left(\log\frac{8(HT)^3}{\delta}\right)^{3/2}
\]
with probability at least $1-\delta$ against any adaptive opponent.
The first player needs neither the tree nor a bound on $d_X$.
If $A$ is the maximum number of actions at any of its information sets,
each episode takes $\Oh(HA)$ time. The algorithm stores information
only at nodes it has encountered.

When both players use our algorithm, the sample complexity for learning an
$\eps$-Nash equilibrium improves from $\toh(H^2(d_X+d_Y)/\eps^2)$ to
$\toh(H(d_X+d_Y)/\eps^2)$ (Corollary~\ref{cor:self}).
Table~\ref{tab:rates} summarizes the
comparison. Thus discovering the tree during play incurs at most a
logarithmic cost in the minimax rate.

\paragraph{Technical ideas.}
A player observing a single trajectory needs to estimate the losses of
actions that may be sampled with very small probabilities. We use the
estimated reach of each action to determine how much regularization is
needed to stabilize its update. A difficulty specific to extensive-form
games is that increasing the entropy weight at a child reduces the
curvature available to its parent action in realization coordinates.
We compensate for this reduction by propagating the weight increases
from children to parents. This allows us to control the stability and
estimation costs using the same local counts.

The resulting weights can increase the comparator's regularization
cost by a factor of $H$ under uniform reference policies. We use
empirical action frequencies to control this cost. The number of visits
to a child cannot exceed the number of times its parent action was
selected. Consequently, the product of
smoothed empirical action frequencies along any discovered path admits
an inverse polynomial lower bound. Taking logarithms then bounds the
cost of the whole path without summing a separate bound at each depth.

The count inequality compares frequencies at a common episode.
The regularization weights, however, can increase at different episodes
across nodes. We center each increase at the average of the local action
frequencies since the node was first visited. Convexity of relative
entropy then allows us to group the penalties by the episode at which
the frequencies were evaluated. In Section~\ref{sec:time}, we derive
a common upper bound on the time-dependent coefficients across nodes.
Consequently the path bound applies to the sum of the penalties over
all depths.

\section{Preliminaries}\label{sec:model}

\paragraph{Notation.}
For a positive integer $m$, let $[m]=\{1,\ldots,m\}$. For a finite set
$S$, let $\Delta(S)$ be the set of probability distributions on $S$ and
$\Unif(S)$ the uniform distribution on $S$. For $p,r\in\Delta(S)$ with
$r>0$, write $\KL(p\Vert r)=\sum_{a:p(a)>0}p(a)\log(p(a)/r(a))$.
We write $\ind\{\cdot\}$ for an indicator and $\ip{\cdot}{\cdot}$
for the Euclidean inner product. All logarithms are natural.

\paragraph{Problem formulation.}
We consider a finite two-player zero-sum extensive-form game with perfect
recall and horizon $H$ \citep{kozuno,bai,fiegel}. At stage $h\in[H]$,
the state $s_h\in\mathcal S_h$ determines the players' information sets
through fixed maps $\phi_h^X$ and $\phi_h^Y$. The first player observes
$x_h=\phi_h^X(s_h)\in\X_h$ and the second observes
$y_h=\phi_h^Y(s_h)\in\mathcal Y_h$. The players simultaneously choose
actions $a_h\in\A(x_h)$ and $b_h\in\mathcal B(y_h)$.
The environment dynamics are specified by the initial state distribution
$\rho$ and the kernels $K_1,\ldots,K_H$. Conditional on the current
state and actions, the first player's loss and the next state satisfy
\[
 (\ell_h,s_{h+1})\sim K_h(\cdot\mid s_h,a_h,b_h),
 \qquad \ell_h\in[0,1],
\]
where $s_{H+1}$ is a terminal state. The second player incurs loss
$1-\ell_h$.

Each action set is finite and nonempty. A behavioral policy $\pi$ of
the first player specifies a distribution
$\pi_x\in\Delta(\A(x))$ at each $x\in\X=\bigcup_{h=1}^H\X_h$.
The second player's policy $\nu$ is defined analogously on
$\mathcal Y=\bigcup_{h=1}^H\mathcal Y_h$.
Let $\Prb_{\pi,\nu}$ and $\E_{\pi,\nu}$ denote probability and
expectation under $(\pi,\nu)$. The first player's expected cumulative
loss is
\[
 J(\pi,\nu)=\E_{\pi,\nu}\!\left[\sum_{h=1}^H\ell_h\right].
\]
The first player minimizes $J$ and the second player maximizes it.

We assume that each information set determines its stage and the
sequence of the player's preceding information sets and actions.
For example, every history reaching $x\in\X_h$ has the same sequence
$(x_1,a_1,\ldots,x_{h-1},a_{h-1})$ for the first player.

\paragraph{Information set tree.}
We describe the learning problem for the first player. For each
$x\in\X_h$ with $h>1$, let $\Pa(x)=(x_{h-1},a_{h-1})$ be its unique
preceding pair. For a root $x\in\X_1$, set $\Pa(x)=\varnothing$.
The children of a pair $(x,a)$ are
$\Ch(x,a)=\{x'\in\X:\Pa(x')=(x,a)\}$.
The same pair $(x,a)$ may have several children because different
underlying states, opponent actions, or state transitions can yield
different observations. Every legal action at a stage $h<H$ has at
least one possible successor.
We write
\[
 A_x=|\A(x)|,\qquad A=\max_{x\in\X}A_x,\qquad
 d_X=\sum_{x\in\X} A_x,\qquad d_Y=\sum_{y\in\mathcal Y}|\mathcal B(y)|.
\]
Here $A$ is the first player's maximum number of actions at an information
set. We write $d=d_X$ when analyzing the first player alone.
We allow $A_x=1$, in which case the action at $x$ is forced.

\paragraph{Trajectory feedback.}
The environment dynamics remain fixed across all $T$ episodes.
The learner knows $H$ and $T$. The dynamics, the information set
tree, and $d$ are unknown. Before episode $t$, the learner selects
$\pi_t$ using its past observations. Write $\pi_{t,x}$ for the action
distribution of $\pi_t$ at $x$. The opponent may choose $\nu_t$
adaptively based on the entire history of preceding episodes. Both
policies are fixed before the episode is sampled.

At stage $h$ of episode $t$, the learner observes $x_{t,h}$ and the
legal actions $\A(x_{t,h})$, samples $a_{t,h}\sim\pi_{t,x_{t,h}}$, and
observes $\ell_{t,h}$. The players sample their actions using independent
private randomness. The learner's feedback consists of a single trajectory
\[
 \big(x_{t,h},\A(x_{t,h}),a_{t,h},\ell_{t,h}\big)_{h=1}^H.
\]

\paragraph{Realization plans.}
The probability of reaching $x$ and taking action $a$ depends on both
players' policies and the environment dynamics.
The sequence form \citep{koller} separates the learner's contribution
to this probability. Define the realization plan $q^\pi$ of $\pi$ recursively by
\[
 q^\pi_{\varnothing}=1,\qquad q^\pi_{x,a}=q^\pi_{\Pa(x)}\pi_x(a).
\]
Thus $q^\pi_{x,a}$ is the product of the learner's action probabilities
along the sequence ending at $(x,a)$.
The set of realization plans is
\[
 \Q=\left\{q\in\mathbb R_+^d:
      \sum_{a\in\A(x)}q_{x,a}=q_{\Pa(x)}
      \text{ for every }x\in\X\right\},
 \qquad q_{\varnothing}=1.
\]
The map $\pi\mapsto q^\pi$ is onto $\Q$ but need not be one-to-one.
For $u\in\Q$, let $\pi^u$ denote any policy satisfying $q^{\pi^u}=u$.
If $u_{\Pa(x)}>0$, then $\pi^u_x(a)=u_{x,a}/u_{\Pa(x)}$.
If $u_{\Pa(x)}=0$, then $u_{x,a}=0$ for every $a\in\A(x)$, so $\pi^u_x$
can be chosen arbitrarily.

\paragraph{Reach probabilities and losses.}
Fix $\nu$, $x\in\X_h$, and $a\in\A(x)$. For any $\pi$ with
$q^\pi_{x,a}>0$, define
\[
 P^\nu(x)=\frac{\Prb_{\pi,\nu}(x_h=x)}{q^\pi_{\Pa(x)}},
 \qquad
 \bar\ell_{x,a}^\nu=
 \begin{cases}
  \E_{\pi,\nu}[\ell_h\mid x_h=x,\,a_h=a], & P^\nu(x)>0,\\
  0, & P^\nu(x)=0.
 \end{cases}
\]
By perfect recall, the learner's contribution to the probability of
each history reaching $x$ is $q^\pi_{\Pa(x)}$, and that of each history
ending at $(x,a)$ is $q^\pi_{x,a}$. These factors cancel in the ratio and the
conditional expectation, respectively, so neither quantity depends
on the choice of $\pi$.

Define the loss vector $g^\nu\in\mathbb R^d$ by
$g^\nu_{x,a}=P^\nu(x)\bar\ell_{x,a}^\nu$. Under $(\pi,\nu)$,
the probability of reaching $x$ and taking $a$ is $q^\pi_{x,a}P^\nu(x)$.
Summing the expected loss over all pairs gives
\[
 J(\pi,\nu)
 =\sum_{x\in\X}\sum_{a\in\A(x)}q^\pi_{x,a}P^\nu(x)\bar\ell_{x,a}^\nu
 =\ip{q^\pi}{g^\nu}.
\]

In episode $t$, let $\Prb_t$ and $\E_t$ denote probability and
expectation conditional on the past and the policies $(\pi_t,\nu_t)$.
For $x\in\X_h$ and $a\in\A(x)$, write
\[
 q_t=q^{\pi_t},\qquad g_t=g^{\nu_t},\qquad
 I_{t,x,a}=\ind\{x_{t,h}=x,\,a_{t,h}=a\}.
\]
Summing over histories gives
\begin{equation}\label{eq:reach}
 \Prb_t(I_{t,x,a}=1)=q_{t,x,a}P^{\nu_t}(x),\qquad
 \sum_{x\in\X_1}P^{\nu_t}(x)=1,\qquad
 \sum_{x'\in\Ch(x,a)}P^{\nu_t}(x')=P^{\nu_t}(x)\quad(h<H).
\end{equation}
In the first identity, the learner's policy $\pi_t$ determines the
factor $q_{t,x,a}$, while the opponent's policy $\nu_t$ and the environment
dynamics jointly determine $P^{\nu_t}(x)$. The learner can compute
$q_{t,x,a}$ along its trajectory but generally does not know $P^{\nu_t}(x)$.
By the definition of $\bar\ell_{x,a}^{\nu_t}$,
$\E_t[I_{t,x,a}\ell_{t,h}]=q_{t,x,a}g_{t,x,a}$.

\paragraph{Regret.}
We measure external regret against the best fixed policy
for the sequence of opponent policies played during the $T$ episodes,
\[
 R_T=\sum_{t=1}^T J(\pi_t,\nu_t)-\min_\pi\sum_{t=1}^T J(\pi,\nu_t)
 =\sum_{t=1}^T\ip{q_t}{g_t}
        -\min_{u\in\Q}\sum_{t=1}^T\ip{u}{g_t}.
\]
Our objective is a bound on $R_T$ that holds with probability at least
$1-\delta$ for any adaptive opponent and any prescribed $\delta\in(0,1)$.

\paragraph{Nash equilibrium.}
The duality gap of a policy pair $(\pi,\nu)$ is
\[
 \Gap(\pi,\nu)=\max_{\nu'}J(\pi,\nu')-\min_{\pi'}J(\pi',\nu).
\]
A pair is a Nash equilibrium if and only if its gap is zero. A gap of
at most $\eps$ implies that neither player can improve its expected
loss by more than $\eps$ through a unilateral deviation.

\paragraph{Self-play.}
The two players run separate copies of the algorithm against each
other. Each updates its policy using only its own observations.
The first player's regret is $R_T^X=R_T$. The second player's expected
loss is $H-J(\pi,\nu)$, so its regret is
\[
 R_T^Y=\max_\nu\sum_{t=1}^T J(\pi_t,\nu)-\sum_{t=1}^T J(\pi_t,\nu_t).
\]
Let $q^\nu$ denote the second player's realization plan.
After $T$ episodes, the players return policies $\bar\pi$ and $\bar\nu$
whose realization plans are the averages of the plans played,
\[
 q^{\bar\pi}=\frac1T\sum_{t=1}^T q^{\pi_t},\qquad
 q^{\bar\nu}=\frac1T\sum_{t=1}^T q^{\nu_t}.
\]
Against a fixed opponent, the probability of each history is linear in
the player's realization plan. Hence for any policies $\pi$ and $\nu$,
\[
 J(\bar\pi,\nu)=\frac1T\sum_{t=1}^T J(\pi_t,\nu),\qquad
 J(\pi,\bar\nu)=\frac1T\sum_{t=1}^T J(\pi,\nu_t).
\]
The terms $\sum_{t=1}^T J(\pi_t,\nu_t)$ cancel when we add the regrets.
Dividing by $T$ and using the two identities above gives the duality
gap of the output policies
\citep[see, e.g.,][Theorem~1]{kozuno},
\begin{equation}\label{eq:gap}
 \frac{R_T^X+R_T^Y}{T}
 =\max_{\nu}J(\bar\pi,\nu)-\min_{\pi}J(\pi,\bar\nu)
 =\Gap(\bar\pi,\bar\nu).
\end{equation}

\section{Algorithm Design}\label{sec:alg}
We design a new FTRL algorithm for games with unknown trees.
The challenge is to stabilize local policy updates while controlling
the total regularization cost along each path.
We use estimated reach probabilities to set the local regularization
weights. With uniform reference policies, the total penalty along a
path can be $\Theta(H)$ times the weight at the root.
To avoid this factor, we use time averages of empirical action
frequencies as reference policies.

\paragraph{Sampling and initialization.}
Let $\tau_x$ denote the first episode in which the learner visits $x$,
with $\tau_x=\infty$ if $x$ is never visited. For $t\le \tau_x$, the learner
uses $\pi_{t,x}=\Unif(\A(x))$. During sampling, the learner computes
$q_{t,x,a}=q_{t,\Pa(x)}\pi_{t,x}(a)$ for each sampled pair $(x,a)$,
starting with $q_{t,\varnothing}=1$.

For each discovered pair $(x,a)$, the learner maintains a counter
$\beta_{t,x,a}$ that controls the loss estimate for action $a$ and the
regularization weight at $x$.
The scale of the counters depends on the number of discovered pairs,
which serves as an estimate of the unknown $d$. At the end of episode
$\tau_x$, let $m_x=\sum_{x':\tau_{x'}\le \tau_x} A_{x'}$ and set
\begin{equation}\label{eq:rate}
 B=\log\frac{8(HT)^3}{\delta},\qquad
 \eta_x=\left(4B+\sqrt{BHT/m_x}\right)^{-1},\qquad
 \beta_{\tau_x,x,a}=\eta_x\quad(a\in\A(x)).
\end{equation}
Here $B$ is the logarithmic confidence factor. All nodes discovered in
the same episode share the same $m_x$. Once initialized, $\eta_x$
remains fixed even as new pairs are discovered.

\paragraph{Loss and reach estimates.}
By~\eqref{eq:reach}, the importance weighted loss
$I_{t,x,a}\ell_{t,h}/q_{t,x,a}$ is an unbiased estimate of $g_{t,x,a}$
for $x\in\X_h$ and $a\in\A(x)$. Its second moment can be as large as
$P^{\nu_t}(x)/q_{t,x,a}$. We use implicit exploration \citep{kocak,neu} in
realization coordinates \citep{kozuno} to control this second moment.
Following \citet[Section~5]{fiegel}, we decrease the exploration
offset as the estimated reach increases.

After episode $t$, for each sampled pair $(x,a)=(x_{t,h},a_{t,h})$,
compute
\begin{equation}\label{eq:ix}
 \hP_{t,x,a}=\frac{1}{q_{t,x,a}+1/\beta_{t,x,a}},\qquad
 \hg_{t,x,a}=\ell_{t,h}\hP_{t,x,a},\qquad
 \beta_{t+1,x,a}=\beta_{t,x,a}+\eta_x\hP_{t,x,a}.
\end{equation}
For every unsampled pair set $\hP_{t,x,a}=\hg_{t,x,a}=0$ and leave any
initialized counter unchanged. Each action $a$ at $x$ yields a separate
estimate $\hP_{t,x,a}$ of the same reach probability $P^{\nu_t}(x)$,
whereas $\hg_{t,x,a}$ estimates the loss $g_{t,x,a}$ for action $a$.
For $t>\tau_x$, the counter is fixed before sampling, so
\[
 \E_t[\hP_{t,x,a}]=\frac{q_{t,x,a}P^{\nu_t}(x)}{q_{t,x,a}+1/\beta_{t,x,a}},\qquad
 \E_t[\hg_{t,x,a}]=\frac{q_{t,x,a}g_{t,x,a}}{q_{t,x,a}+1/\beta_{t,x,a}}.
\]
Since $\beta_{t,x,a}=\eta_x(1+\sum_{j<t}\hP_{j,x,a})$, the offset $1/\beta_{t,x,a}$
decreases with the cumulative reach estimate. On the discovery episode
$\beta_{\tau_x,x,a}$ depends on the sampled trajectory. We use the deterministic
bound $0\le\hg_{\tau_x,x,a}\le \hP_{\tau_x,x,a}\le\eta_x$ in this episode.

\paragraph{Regularized objective.}
Let $\lambda_t(x)$ be the sum of the weights of the KL penalties
added at $x$ before episode $t$. Thus $\lambda_t(x)=0$ for $t\le\tau_x$.
Let $\Psi_t$ denote the sum of all penalties added before episode $t$
and $F_t$ the resulting regularized cumulative loss.
After episode $t$, the learner adds a penalty at each visited $x$ with
reference policy $r_{t,x}\in\Delta(\A(x))$ and weight
$\dlambda_t(x)=\lambda_{t+1}(x)-\lambda_t(x)$.
At unvisited nodes $\dlambda_t(x)=0$. The resulting FTRL objective is
\begin{equation}\label{eq:objective}
 \begin{aligned}
 F_{t+1}(u)&=\sum_{j=1}^t\ip{u}{\hg_j}+\Psi_{t+1}(u),\\
 \Psi_{t+1}(u)&=\sum_{x:\tau_x\le t}u_{\Pa(x)}
       \sum_{j=\tau_x}^t\dlambda_j(x)\KL(\pi^u_x\Vert r_{j,x}).
 \end{aligned}
\end{equation}
Starting from $F_1=0$, the learner selects
$q_{t+1}\in\arg\min_{u\in\Q} F_{t+1}(u)$.
The factor $u_{\Pa(x)}$ scales the local divergence by the incoming
realization mass, as in dilated entropy regularization \citep{hoda}.
Each penalty retains the reference policy used when it was introduced.
Thus nonnegative weight increments imply $\Psi_{t+1}(u)\ge\Psi_t(u)$
for every $u$.

\paragraph{Regularization weights.}
For a distribution $r$ with full support, the local penalty expands as
\[
 u_{\Pa(x)}\KL(\pi^u_x\Vert r)
 =\sum_a u_{x,a}\log u_{x,a}-u_{\Pa(x)}\log u_{\Pa(x)}
      -\sum_a u_{x,a}\log r(a).
\]
Consequently the coefficient of $u_{x,a}\log u_{x,a}$ in $\Psi_t$
is $\lambda_t(x)-\sum_{x'\in\Ch(x,a)}\lambda_t(x')$.
For each previously discovered pair $(x,a)$, we require this
coefficient to be at least $\beta_{t,x,a}$. Under this condition, the
contribution of $(x,a)$ to the FTRL stability bound is at most
$q_{t,x,a}\hg_{t,x,a}^2/(2\beta_{t,x,a})$.
The choice of $\beta_{t,x,a}$ relates this bound to the error introduced by
implicit exploration. On a visit to $(x,a)$, \eqref{eq:ix} gives
\begin{equation}\label{eq:joint}
 \frac{q_{t,x,a}\hg_{t,x,a}^2}{2\beta_{t,x,a}}\le\frac{\hP_{t,x,a}}{2\beta_{t,x,a}},
 \qquad
 \ell_{t,h}-q_{t,x,a}\hg_{t,x,a}=\frac{\ell_{t,h}\hP_{t,x,a}}{\beta_{t,x,a}}.
\end{equation}
Both terms are bounded by $\hP_{t,x,a}/\beta_{t,x,a}$, which equals the
relative increase in the counter divided by $\eta_x$.
Given the updated child weights, the smallest weight satisfying the
coefficient constraint for every action at $x$ is
\begin{equation}\label{eq:weight}
 \lambda_{t+1}(x)=\max_{a\in\A(x)}
 \left\{\beta_{t+1,x,a}+\sum_{x'\in\Ch(x,a)}\lambda_{t+1}(x')\right\}.
\end{equation}
We apply this recursion at discovered nodes and assign zero weight to
undiscovered nodes. Since the counters are nondecreasing, backward
induction gives $\dlambda_t(x)\ge0$ for all $t,x$.

\paragraph{Reference policies.}
The weights in~\eqref{eq:weight} determine the stability bound, but the
choice of $r_{t,x}$ also affects the comparator cost $\Psi_{T+1}(u)$.
To quantify the cost of a uniform reference, consider a sequence of $H$
binary decisions. At each of the first $H-1$ decisions one action
continues to the next decision and the other leads to a sequence of
forced moves. Both actions at the last decision terminate the episode.
With unit counters on the entire tree, the successive binary decisions
have weights $H,H-1,\ldots,1$. Under uniform references the policy that
always continues incurs a penalty of $\frac12H(H+1)\log 2$.
Thus the penalty exceeds the root weight by a factor of order $H$.

We use the empirical frequency of each action to control the sum of
divergences along a path. Let $N_{t,x,a}=\sum_{j=1}^t I_{j,x,a}$
and $N_{t,x}=\sum_a N_{t,x,a}$. For $t\ge \tau_x$, define
\begin{equation}\label{eq:freq}
 f_{t,x}(a)=\frac{N_{t,x,a}+1/(HA_x)}{N_{t,x}+1/H}.
\end{equation}
Every visit to $x'\in\Ch(x,a)$ requires selecting $a$ at $x$, so
$N_{t,x,a}\ge N_{t,x'}$. At a common episode $t$, this inequality
allows the numerator at each parent to cancel the visit count in the
denominator at its child. The smoothing mass $1/H$ ensures full support
and increases the product of the denominators along a discovered path
by at most $(1+1/H)^H\le e$.

Why does the algorithm average these frequencies over time? The
increments $\dlambda_t(x)$ at different nodes can occur in different
episodes, whereas the count inequality compares nodes at the same
episode. In the binary example, suppose that in episode $h\in[H]$
the learner continues for $h-1$ decisions and then exits. At the first
visit to each decision, the frequency of continuing is $1/(2(H+1))$.
The product of these first-visit frequencies is $[2(H+1)]^{-H}$.
Evaluating all frequencies at the end of episode $H$ instead gives
\[
 \prod_{h=1}^H\frac{H-h+1/(2H)}{H-h+1+1/H}
 \ge \frac{(H-1)!}{2H\cdot H!}(1+1/H)^{-H}\ge\frac{1}{2eH^2}.
\]
We therefore center each new penalty at the distribution
\begin{equation}\label{eq:reference}
 r_{t,x}=\frac{1}{t-\tau_x+1}\sum_{k=\tau_x}^{t} f_{k,x}.
\end{equation}
The average includes every episode since discovery, including episodes
in which $x$ was unvisited. By convexity of KL in its second argument,
the penalty relative to $r_{t,x}$ is bounded by the average of the
penalties relative to $f_{k,x}$. Section~\ref{sec:time} groups these
terms by $k$ to apply the count inequality along an entire path.

\paragraph{Choice of the counter scale.}
We choose $\eta_x$ to balance the stability and estimation costs
against the comparator's regularization cost. Suppose first that
$d\le HT$ and the learner knows $d$. Consider a common scale
$\eta\le1/(4B)$ for all information sets. By~\eqref{eq:ix}, each relative
increase $(\beta_{t+1,x,a}-\beta_{t,x,a})/\beta_{t,x,a}$ is at most $\eta$.
The sum of $\hP_{t,x,a}/\beta_{t,x,a}$ is therefore at most
$2\log(\beta_{T+1,x,a}/\eta)/\eta$ per discovered pair.
With high probability, $\log(\beta_{T+1,x,a}/\eta)\le B$ for all
discovered pairs. Thus the total contribution of~\eqref{eq:joint}
is of order $Bd/\eta$. The leading bound on the
comparator cost is of order $\eta B^2HT$ (Section~\ref{sec:time}).
Balancing these two terms gives $\eta=\sqrt{d/(BHT)}$ up to constants.
Equation~\eqref{eq:rate} replaces $d$ by the observed count $m_x$ and
ensures $\eta_x\le1/(4B)$, as required by the concentration argument.

\paragraph{Local policy update.}
The minimization in~\eqref{eq:objective} can be implemented by a
backward pass over the sampled path \citep[cf.][Algorithm~3]{fiegel}.
Let $V_t(x)$ be the minimum contribution of the subtree rooted at $x$
to $F_t$ per unit of incoming realization mass, and let
$\dv_t(x)=V_{t+1}(x)-V_t(x)$.
For a visited node $x=x_{t,h}$, write $a_*=a_{t,h}$
and $x'=x_{t,h+1}$, with $x_{t,H+1}$ a dummy terminal node.
Only the sampled child $x'$ can change the continuation cost at $x$.
The resulting increase in the cost of selecting $a_*$ is
\[
 z_t(x)=\hg_{t,x,a_*}+\dv_t(x'),
\]
where $\dv_t(x')=0$ at the terminal node. The first term accounts for
the loss at $x$ and the second for the change in the optimal regularized
continuation cost.

Fix a distribution $p$ at $x$ and minimize over all descendants.
The resulting contribution to $F_t$ equals
$V_t(x)+\lambda_t(x)\KL(p\Vert\pi_{t,x})$ per unit of incoming
realization mass. The new loss and continuation cost add
$z_t(x)p(a_*)$, and the new penalty adds
$\dlambda_t(x)\KL(p\Vert r_{t,x})$. Hence $\pi_{t+1,x}$ and $\dv_t(x)$
are the minimizer and minimum, respectively, of
\begin{equation}\label{eq:local}
 \min_{p\in\Delta(\A(x))}
 \left\{z_t(x)p(a_*)+\lambda_t(x)\KL(p\Vert\pi_{t,x})
                  +\dlambda_t(x)\KL(p\Vert r_{t,x})\right\}.
\end{equation}
Define the unnormalized weights
\[
 w_{t,x}(a)=\exp\!\left(
 \frac{\lambda_t(x)\log\pi_{t,x}(a)+\dlambda_t(x)\log r_{t,x}(a)
       -z_t(x)\ind\{a=a_*\}}{\lambda_{t+1}(x)}\right).
\]
Solving~\eqref{eq:local} gives
\begin{equation}\label{eq:solve}
 \pi_{t+1,x}(a)=\frac{w_{t,x}(a)}{\sum_{a'} w_{t,x}(a')},
 \qquad
 \dv_t(x)=-\lambda_{t+1}(x)\log\sum_a w_{t,x}(a).
\end{equation}
The update takes a weighted geometric mean of $\pi_{t,x}$ and
$r_{t,x}$ and multiplies the weight of $a_*$ by
$\exp(-z_t(x)/\lambda_{t+1}(x))$ before normalizing.
The weight of the reference in the geometric mean is
$\dlambda_t(x)/\lambda_{t+1}(x)$. It equals one on the first visit and
zero when $\lambda_t(x)$ remains unchanged.

\paragraph{Implementation.}
For each discovered pair $(x,a)$ maintain
$U_{t,x,a}=\sum_{x'\in\Ch(x,a)}\lambda_t(x')$. At a visited pair, the
increment $\dlambda_t(x')$ from its sampled child suffices to update this
sum in~\eqref{eq:weight}. All other child sums at $x$ remain unchanged.
For~\eqref{eq:reference}, suppose $x$ was last visited in episode $k<t$.
The frequencies are constant between visits, so the increment to the
stored sum is $(t-k-1)f_{k,x}+f_{t,x}$. On the first visit the sum is
$f_{t,x}$. These updates take $\Oh(A_x)$ time.

\begin{algobox}{Adaptive FTRL with empirical references}
\label{alg:local}
\textbf{Input.} Horizon $H$, episode budget $T$, and failure probability $\delta$.\\
\textbf{Initialize.} Set $B=\log(8(HT)^3/\delta)$ and start with an empty tree.
For each discovered pair $(x,a)$, maintain
$U_{t,x,a}=\sum_{x'\in\Ch(x,a)}\lambda_t(x')$.\\
\textbf{For $t=1,\ldots,T$ do}
\begin{enumerate}
\setlength{\itemsep}{3pt}
\setlength{\parskip}{0pt}
\item \textbf{Sample a trajectory.} Set $q_{t,\varnothing}=1$.
For $h=1,\ldots,H$, observe $x=x_{t,h}$ and $\A(x)$.
On a first visit, set $\tau_x=t$, $\pi_{t,x}=\Unif(\A(x))$, $\lambda_t(x)=0$,
and initialize the counts and child sums at $x$ to zero.
Sample $a_{t,h}\sim\pi_{t,x}$, observe $\ell_{t,h}$, and store
$q_{t,x,a_{t,h}}=q_{t,\Pa(x)}\pi_{t,x}(a_{t,h})$.
\item \textbf{Initialize the new counters.} After the trajectory is complete,
let $m$ be the total number of distinct pairs discovered so far.
For each new $x$, set $m_x=m$, compute $\eta_x$ by~\eqref{eq:rate},
and set $\beta_{t,x,a}=\eta_x$ for every $a\in\A(x)$.
\item \textbf{Update the policy along the sampled path.}
At a dummy terminal node $x_{t,H+1}$,
set $\dlambda_t(x_{t,H+1})=\dv_t(x_{t,H+1})=0$.
For $h=H,\ldots,1$, let $x=x_{t,h}$, $a_*=a_{t,h}$, and $x'=x_{t,h+1}$.
\begin{enumerate}
\setlength{\itemsep}{3pt}
\item Use $q_{t,x,a_*}$ and $\ell_{t,h}$ to compute $\hP_{t,x,a_*}$, $\hg_{t,x,a_*}$,
and $\beta_{t+1,x,a_*}$ by~\eqref{eq:ix}.
\item Set $U_{t+1,x,a_*}=U_{t,x,a_*}+\dlambda_t(x')$. Leave other actions'
counters and child sums unchanged. Compute
\[
 \lambda_{t+1}(x)=\max_a\{\beta_{t+1,x,a}+U_{t+1,x,a}\},\qquad
 \dlambda_t(x)=\lambda_{t+1}(x)-\lambda_t(x).
\]
\item Update $N_{t,x,a_*}$ and $N_{t,x}$, then compute $f_{t,x}$ and
$r_{t,x}$ by~\eqref{eq:freq} and~\eqref{eq:reference}.
\item Set $z_t(x)=\hg_{t,x,a_*}+\dv_t(x')$ and compute $\pi_{t+1,x}$ and $\dv_t(x)$
by~\eqref{eq:solve}.
\end{enumerate}
\end{enumerate}
\end{algobox}

\paragraph{Computational complexity.}
Sampling and policy updates scan each visited action set a constant
number of times. Since the local policy remains fixed between visits,
each player can accumulate contributions to the average realization
plan in one pass down the sampled path before updating the policy
\citep{kozuno}. Each episode therefore takes
$\Oh(\sum_{h=1}^H A_{x_{t,h}})\le\Oh(HA)$ time per player.
Let $d_{\rm seen}$ count the information set and action pairs discovered
during play. Storage and the final averaging pass each cost
$\Oh(d_{\rm seen})$. Since $d_{\rm seen}\le HAT$, the total time per
player is $\Oh(HAT)$. We count scalar arithmetic, elementary functions,
scalar random draws, and lookups by information set identifier as
constant-time operations.

\paragraph{Comparison with existing algorithms.}
Adaptive FTRL \citep[Section~5]{fiegel} determines the inverse learning
rate at $x$ using the maximum estimated reach over the subtree of $x$.
Equation~\eqref{eq:weight} first sums the child weights for each action
and then takes the maximum over actions. With all counters set to one
on the discovered tree, it recovers the weights of dilatable global
entropy \citep[Eq.~(9)]{fks}. LocalOMD \citep[Algorithm~2]{local}
also uses two divergences in its local update. It samples from a fixed
policy and centers additional regularization at the initial policy.
In~\eqref{eq:local}, the learner samples from $\pi_t$ and centers each
increment at $r_{t,x}$ estimated from the observed trajectories.
\FloatBarrier

\section{Theoretical Guarantees and Analysis}

\subsection{Regret and Sample Complexity}

\begin{theorem}[Regret with an unknown tree]\label{thm:upper}
Fix $H,T\ge1$ and $\delta\in(0,1)$. Under the feedback model of
Section~\ref{sec:model}, for every adaptive opponent the regret of
Algorithm~\ref{alg:local} satisfies, with probability at least $1-\delta$,
\[
 R_T\le 24\sqrt{HdT}\left(\log\frac{8(HT)^3}{\delta}\right)^{3/2}.
\]
\end{theorem}

Theorem~\ref{thm:upper} improves the $\toh(H\sqrt{dT})$ regret bound
of Adaptive FTRL \citep[Theorem~5.1]{fiegel} by a factor of $\sqrt H$
up to logarithmic factors. For general action sets, our bound has the
same polynomial dependence on $H,d,T$ as that of Balanced FTRL with
a known tree.

\paragraph{Comparison with the minimax lower bound.}
For $d\ge 2H$ and $T\ge\lfloor d/H\rfloor$, Theorem~\ref{thm:upper}
matches the lower bound of \citet[Theorem~C.1]{fiegel} up to logarithmic
factors. To see how the horizon enters the lower bound, let
$K=\lfloor d/H\rfloor$ and consider a bandit with $K$ arms. The player selects an arm
at the first stage. Each arm leads to its own chain of forced moves.
The same Bernoulli loss is repeated at all $H$ stages, so each episode
reveals only one sample from the chosen arm. The regret is therefore
$H$ times the bandit regret, yielding an $\Omega(\sqrt{HdT})$ lower
bound at fixed confidence.

When $d<2H$, the player cannot choose between two arms at the first
stage. Under perfect recall, the first $2H-d$ stages each admit only
one action, so their losses cancel in the regret. To cover both regimes,
let $L=\min\{H,d-H\}$ and $n=d-H+L$ count the stages and pairs left
after excluding the first $\max\{0,2H-d\}$ stages.
Under the assumptions of Theorem~\ref{thm:upper}, the same algorithm
satisfies, with probability at least $1-\delta$,
\begin{equation}\label{eq:sharp}
 R_T\le\min\left\{LT,\;
 24\sqrt{LnT}\left(\log\frac{8(HT)^3}{\delta}\right)^{3/2}\right\}.
\end{equation}
We prove~\eqref{eq:sharp} in Appendix~\ref{app:sharp}. When $d=H$,
all actions are forced and $R_T=0$. For $d>H$, Proposition~\ref{prop:lower}
gives a lower bound of $\Omega(\min\{LT,\sqrt{(d-H)LT}\})$ at fixed
confidence. Since $(d-H)L\le Ln\le 2(d-H)L$, the two bounds match
up to logarithmic factors for every $T\ge1$.

\begin{corollary}[Learning a Nash equilibrium]\label{cor:self}
Suppose both players run Algorithm~\ref{alg:local} in a fixed zero-sum
game with independent randomness and failure parameter $\delta/2$ each.
Let $d_X,d_Y$ be their respective numbers of information set and action
pairs. With probability at least $1-\delta$,
\[
 \Gap(\bar\pi,\bar\nu)
 \le 24\sqrt{\frac{2H(d_X+d_Y)}{T}}
       \left(\log\frac{16(HT)^3}{\delta}\right)^{3/2}.
\]
Thus $\toh(H(d_X+d_Y)/\eps^2)$ episodes suffice for gap at most $\eps$.
\end{corollary}

The corollary follows by applying Theorem~\ref{thm:upper} to both players
in~\eqref{eq:gap} and using $\sqrt{d_X}+\sqrt{d_Y}\le\sqrt{2(d_X+d_Y)}$.
Neither player needs to know $d_X$ or $d_Y$ to run the algorithm for a
given $T$. Choosing $T$ for a target accuracy may require upper bounds
on these quantities.

\subsection{Regret Analysis}\label{sec:time}

We outline the proof of Theorem~\ref{thm:upper}. The main challenge is
to bound the regularization cost along an entire path without introducing
an extra factor of $H$. Appendix~\ref{app:reduction}
gives the full proof. We assume $d\le HT$, since otherwise
$R_T\le HT\le\sqrt{HdT}$.

\paragraph{Step 1. Decompose the regret.}
The stability term $\operatorname{Stab}_t$ measures the reduction in
estimated loss from switching to $q_{t+1}$ minus the increase in $F_t$,
\[
 \operatorname{Stab}_t=\ip{q_t-q_{t+1}}{\hg_t}
                 -\big(F_t(q_{t+1})-F_t(q_t)\big).
\]
Since each new KL penalty is nonnegative, telescoping the minima of
the FTRL objectives in~\eqref{eq:objective} gives, for every $u\in\Q$,
\begin{equation}\label{eq:decomp}
 \sum_{t=1}^T\ip{q_t-u}{g_t}
 \le
 \underbrace{\sum_{t=1}^T\operatorname{Stab}_t}_{\text{stability}}
 +\underbrace{\sum_{t=1}^T\ip{q_t-u}{g_t-\hg_t}}_{\text{estimation error}}
 +\underbrace{\Psi_{T+1}(u)}_{\text{regularization cost}}.
\end{equation}

\paragraph{Step 2. Bound stability and estimation error.}
For each previously discovered pair, the curvature of $F_t$ bounds
its contribution to stability by $q_{t,x,a}\hg_{t,x,a}^2/(2\beta_{t,x,a})$.
By~\eqref{eq:joint}, both this bound and the difference between the
observed loss and $q_{t,x,a}\hg_{t,x,a}$ on a visit are at most
$\hP_{t,x,a}/\beta_{t,x,a}$. This ratio equals the counter's relative
increase divided by $\eta_x$, so its sum over episodes grows only
logarithmically in the final counter.
Implicit exploration controls the comparator's estimation error
uniformly over $u$, while a martingale bound controls the difference
between the learner's observed and expected losses.
Together these bounds give $\Oh(B^2d+B^{3/2}\sqrt{HdT})$ for the first
two terms of~\eqref{eq:decomp} with high probability.

\paragraph{Step 3. Bound the cumulative regularization weights.}
A new discovery can cause a large increase in $\lambda_t(x)$ even when
$P^{\nu_t}(x)$ is small. We therefore bound the cumulative weight at
each node. For $x\in\X_h$, let $D_j(x)$ count the nodes first discovered
in episode $j$ in the subtree rooted at $x$. Set
\[
 E_j(x)=D_j(x)+(H-h+1)P^{\nu_j}(x),\qquad
 \eta_*=\min\{1/(4B),\sqrt{d/(BHT)}\}.
\]
Since $\eta_x\le\eta_*$, concentration of the reach estimates gives
$\beta_{k+1,x,a}\le 3\eta_*+2\eta_*\sum_{j=\tau_x}^k P^{\nu_j}(x)$
on the same event as in Step~2. In the recursion~\eqref{eq:weight},
$D_j(x)$ accounts for the additive term at newly discovered nodes.
For each action, the children's reach probabilities sum to at most
the parent's, so each remaining stage contributes at most one copy
of $P^{\nu_j}(x)$. Backward induction then gives
\begin{equation}\label{eq:mass}
 \lambda_{k+1}(x)\le 3\eta_*\sum_{j=\tau_x}^k E_j(x)
 \qquad (\tau_x\le k\le T).
\end{equation}

\paragraph{Step 4. Bound the regularization cost along a path.}
The weights at different depths may increase in different episodes.
By convexity of KL, the average in~\eqref{eq:reference} lets us group
penalties by the episode $k$ at which the frequencies $f_{k,x}$ were
evaluated. Summation by parts and~\eqref{eq:mass} bound the total weight
assigned to $f_{k,x}$ for $k\ge\tau_x$ by
\[
 \sum_{t=k}^T\frac{\dlambda_t(x)}{t-\tau_x+1}
 \le 3\eta_*\sum_{j=1}^T\frac{E_j(x)}{1+|j-k|}.
\]
The factor $1/(1+|j-k|)$ is common to all nodes. For fixed $j,k$,
we can therefore sum the divergences along a random path through
nodes discovered by $k$. Indeed, $\sum_{x'\in\Ch(x,a)}E_j(x')\le E_j(x)$
allows us to sample a path under $\pi^u$ that visits each such $x$
with probability proportional to $u_{\Pa(x)}E_j(x)$.
Since cross entropy bounds KL from above, it suffices to bound the
log loss along each path. For a path of length $m$ with pairs
$(x_h,a_h)_{h=1}^m$, the counts at episode $k$ satisfy
$N_{k,x_h,a_h}\ge N_{k,x_{h+1}}$ for $h<m$. The intermediate counts
therefore cancel in the product of the smoothed frequencies, giving
\[
 \sum_{h=1}^m -\log f_{k,x_h}(a_h)\le\log(eHAT).
\]
Since $\sum_k(1+|j-k|)^{-1}\le1+2\log T$ and the total root mass
over all $j$ is at most $d+HT$, we obtain
$\Psi_{T+1}(u)\le 3\eta_*B^2(d+HT)\le6B^{3/2}\sqrt{HdT}$.
Combining this bound with Step~2 in~\eqref{eq:decomp} and using
$\min\{HT,B^2d\}\le B\sqrt{HdT}$ gives Theorem~\ref{thm:upper}.

\section{Related Work}

\paragraph{Full feedback.}
When the game tree, transition probabilities, and payoffs are known,
the sequence form allows one to compute a Nash equilibrium by linear
programming \citep{koller} or by applying first-order methods to a
saddle point problem \citep{hoda,fks}. An alternative is to minimize
external regret in repeated play. In two-player zero-sum games, this
yields an equilibrium guarantee for the average strategies
\citep{freund1999adaptive}. Counterfactual regret minimization
implements this approach by traversing the game tree to evaluate
alternative actions at each information set \citep{zinkevich2007}.

\paragraph{Trajectory feedback.}
With one sampled trajectory per episode, the player must estimate
the losses of actions it did not take. Model-based methods first
estimate the game from the trajectories and then plan in the learned
model \citep{zhang2021certifying}. Model-free methods estimate
losses or regrets directly from the trajectories
\citep{lanctot,stochastic,fs,kozuno,local}. With only an aggregate
loss, this leads to bandit linear optimization over realization plans
\citep{bandit,maiti}. We study the setting in which the player observes
a separate loss at each visited information set.

Within this setting, a key distinction is whether the player knows
its information set tree before play. With a known tree, \citet{bai}
use descendant counts to construct balanced exploration policies
and obtain $\toh(\sqrt{H^3d_X T})$ regret with Balanced OMD.
\citet{fiegel} improve this bound to $\toh(\sqrt{Hd_X T})$ with
Balanced FTRL and establish a matching lower bound up to logarithmic
factors for general action sets. When the tree is unknown, their
Adaptive FTRL algorithm achieves $\toh(H\sqrt{d_X T})$ regret.
We match the $\toh(\sqrt{Hd_X T})$ guarantee of Balanced FTRL without
prior knowledge of the tree or its size.

\section{Conclusion}

We study regret minimization in extensive-form games where a player
learns its information set tree from one trajectory per episode.
Our algorithm guarantees $\toh(\sqrt{Hd_X T})$ regret for the first player
with high probability in $\Oh(HA)$ time per episode. For general action sets, this matches
the minimax regret rate up to logarithmic factors. When both players
run the algorithm, they can learn an $\eps$-Nash equilibrium in
$\toh(H(d_X+d_Y)/\eps^2)$ episodes, improving the sample complexity
of Adaptive FTRL by a factor of $H$.

\subsection*{AI use statement}
We used GPT-6 Astra to help develop and check the proofs, and revise the manuscript. The author takes responsibility for
the final content of this paper.

\bibliography{ref}
\bibliographystyle{plainnat}

\clearpage
\appendix
\section{Proof of Theorem~\ref{thm:upper}}\label{app:reduction}

Assume $d\le HT$, since otherwise $R_T\le HT\le\sqrt{HdT}$.
Recall that $B=\log(8(HT)^3/\delta)$ and
$\eta_*=\min\{1/(4B),\sqrt{d/(BHT)}\}$. Since $m_x\le d$,
\eqref{eq:rate} gives $\eta_x\le\eta_*$ at every discovered node.

\subsection{Step 1. Local minimization and regret decomposition}

Consider the subtree rooted at $x$ with unit incoming realization mass.
Let $V_t(x)$ be the minimum of its contribution to $F_t$.
Let $G_t(x,p)$ be the minimum of the subtree contribution with the
distribution at $x$ fixed to $p$, optimizing only at strict descendants
of $x$. We claim that
\[
 G_t(x,p)=V_t(x)+\lambda_t(x)\KL(p\Vert\pi_{t,x}).
\]
This holds at initialization with $V_1(x)=\lambda_1(x)=0$.
Because all terms in the subtree objective scale linearly with incoming
mass, the combined contribution of the children to $G_t(x,p)$ is
$\sum_a p(a)\sum_{x'\in\Ch(x,a)} V_t(x')$. During episode $t$ only the
sampled child can change this contribution. Its minimum increases by
$\dv_t(x')$, multiplied by $p(a_*)$ in the parent's objective.
Adding the current loss estimate and the new local penalty yields
\[
 G_{t+1}(x,p)
 = V_t(x)+z_t(x)p(a_*)+\lambda_t(x)\KL(p\Vert\pi_{t,x})
                   +\dlambda_t(x)\KL(p\Vert r_{t,x}).
\]
By~\eqref{eq:solve}, the last three terms equal
$\dv_t(x)+\lambda_{t+1}(x)\KL(p\Vert\pi_{t+1,x})$ for every $p$.
In particular $V_{t+1}(x)=V_t(x)+\dv_t(x)$.
This proves the identity by induction from the last stage to
the first in each episode. Nodes outside the path keep the same objective
and policy. Applying the identity at the roots gives
$q_t\in\arg\min_{u\in\Q}F_t(u)$.

Since the additional penalty $\Psi_{t+1}-\Psi_t$ is nonnegative,
the definition of $\operatorname{Stab}_t$ in Section~\ref{sec:time} gives
\[
 F_{t+1}(q_{t+1})-F_t(q_t)
 \ge \ip{q_{t+1}}{\hg_t}+F_t(q_{t+1})-F_t(q_t)
 =\ip{q_t}{\hg_t}-\operatorname{Stab}_t.
\]
Summing over $t$ and using $F_1=0$ and
$F_{T+1}(q_{T+1})\le F_{T+1}(u)$ yields
\[
 \sum_{t=1}^T\ip{q_t-u}{\hg_t}
 \le \sum_{t=1}^T\operatorname{Stab}_t+\Psi_{T+1}(u).
\]
Adding $\sum_t\ip{q_t-u}{g_t-\hg_t}$ to both sides proves~\eqref{eq:decomp}.

\subsection{Step 2. Stability and estimation error}

\begin{lemma}[Stability, estimation error, and counter growth]\label{lem:reduction}
With probability at least $1-\delta$, for every $u\in\Q$,
\begin{equation}\label{eq:reduction}
 \sum_{t=1}^T\operatorname{Stab}_t+\sum_{t=1}^T\ip{q_t-u}{g_t-\hg_t}
 \le 15B^2d+11B^{3/2}\sqrt{HdT}.
\end{equation}
On the same event, for every discovered pair $(x,a)$ and $\tau_x\le k\le T$,
\begin{equation}\label{eq:counter}
 \beta_{k+1,x,a}\le\eta_*\left(3+2\sum_{j=\tau_x}^kP^{\nu_j}(x)\right).
\end{equation}
\end{lemma}

For each pair $(x,a)$, let $C_{k,x,a}=\sum_{t=1}^k \hP_{t,x,a}$,
with $C_{0,x,a}=0$. The update~\eqref{eq:ix} gives
$\beta_{t,x,a}=\eta_x(1+C_{t-1,x,a})$ for $t\ge\tau_x$.

\paragraph{Stability.}
Write $h(v,w)=v\log(v/w)-v+w$ for $v\ge0$, $w>0$, with $h(0,w)=w$.
All conditional action probabilities are positive in exact arithmetic,
so $q_t$ lies in the relative interior of $\Q$. The first derivative of
$F_t$ at $q_t$ along a feasible displacement is zero. In the entropy
expansion in Section~\ref{sec:alg}, only the terms of the form $u_{x,a}\log u_{x,a}$
contribute to the Bregman divergence. Thus
\begin{align}
 F_t(u)-F_t(q_t)
 &=\sum_{x,a}\left(\lambda_t(x)-\sum_{x'\in\Ch(x,a)}\lambda_t(x')\right)
                    h(u_{x,a},q_{t,x,a})\notag\\
 &\ge\sum_{x:\tau_x<t}\sum_{a\in\A(x)} \beta_{t,x,a}h(u_{x,a},q_{t,x,a}).
 \label{eq:curvature}
\end{align}
Root incoming masses are fixed. The coefficients at previously unseen
nodes are zero, and the remaining coefficients satisfy~\eqref{eq:weight}.
The formula extends to boundary comparators by continuity.

To bound the stability term $\operatorname{Stab}_t$ in~\eqref{eq:decomp},
apply~\eqref{eq:curvature} at $u=q_{t+1}$ and maximize each coordinate
separately. For a sampled pair $(x,a)$ at a previously discovered node,
write $q=q_{t,x,a}$, $\beta=\beta_{t,x,a}$ and $z=\hg_{t,x,a}$. Its contribution to
the upper bound is at most
\[
 \sup_{v\ge0}\{z(q-v)-\beta h(v,q)\}
 =q[z-\beta(1-e^{-z/\beta})]\le qz^2/(2\beta).
\]
The maximizer is $qe^{-z/\beta}$, and the inequality follows from
$1-e^{-s}\ge s-s^2/2$ for $s\ge0$. For a node discovered in the
current episode, we bound the contribution of its selected action by
$q_{t,x,a}\hg_{t,x,a}\le1$. All unselected coordinates contribute at most
zero. By~\eqref{eq:joint}, summing over episodes gives
\begin{equation}\label{eq:stability}
 \sum_t\operatorname{Stab}_t\le d+
  \frac12\sum_{x:\tau_x\le T}\sum_{a\in\A(x)}
                   \sum_{t=\tau_x}^T\frac{\hP_{t,x,a}}{\beta_{t,x,a}} .
\end{equation}

\paragraph{Concentration after a random discovery time.}
We adapt the implicit exploration argument of \citet[Lemma~1]{neu}
and the treatment of adaptive offsets in \citet[Lemma~D.1 and Appendix~G]{fiegel}.
The offsets in~\eqref{eq:ix} are predictable after the discovery episode. On that episode the rate depends on the complete
trajectory, so we bound the first estimate separately.

\begin{lemma}[Uniform bounds for the estimated counts and losses]\label{lem:ix}
With probability at least $1-\delta/2$, for every discovered pair
$(x,a)$ and every $k\in\{\tau_x,\ldots,T\}$,
\begin{align}
 1+C_{k,x,a}&\le3+2\sum_{j=\tau_x}^k P^{\nu_j}(x),\label{eq:count}\\
 \sum_{t=1}^k(\hg_{t,x,a}-g_{t,x,a})
    &\le2+4B\eta_*\sum_{j=1}^k P^{\nu_j}(x).\label{eq:excess}
\end{align}
\end{lemma}

\begin{proof}
Fix a pair $(x,a)$ with $x\in\X_h$. If $\tau_x>T$ there is no claim.
Otherwise condition on the history through the end of episode $\tau_x$, including
all information used to compute $m_x$. At this point $\eta_x$ is fixed.
The first estimate satisfies $0\le\hg_{\tau_x,x,a}\le \hP_{\tau_x,x,a}\le\eta_x$.
The rest of the argument concerns $t>\tau_x$.

Write $q=q_{t,x,a}$ and $\Gamma_t=1/\beta_{t,x,a}=1/[\eta_x(1+C_{t-1,x,a})]$.
On a visit take $c_t=1$ or $c_t=\ell_{t,h}$, with conditional mean $\bar c_t$
given a visit. Set $c_t=0$ off the visit event. If $P^{\nu_t}(x)=0$, any
choice of $\bar c_t\in[0,1]$ gives the same product $P^{\nu_t}(x)\bar c_t$. For a
predictable $0<\xi\le\Gamma_t$, let $s=\xi/(q+\Gamma_t)<1$.
For $0\le c\le1$,
\[
 e^{sc}-1\le\frac{sc}{1-s}\le\frac{\xi c}{q}.
\]
The first inequality follows by comparing the exponential series to the
geometric series. Since $\Prb_t(I_{t,x,a}=1)=qP^{\nu_t}(x)$, it follows that
\begin{equation}\label{eq:mgf}
 \E_t\exp\left(\xi\left[
 \frac{I_{t,x,a}c_t}{q+\Gamma_t}-P^{\nu_t}(x)\bar c_t\right]\right)\le1.
\end{equation}
This step allows the observed loss to be random and correlated with other
losses on the same trajectory.

For each of the $T+1$ values $\xi=2^{-b}/\eta_x$ with $0\le b\le T$
integer, multiply the exponent in~\eqref{eq:mgf} by
$\ind\{\xi\le\Gamma_t\}$. This indicator is predictable, so successive
conditioning gives an exponential moment at most one for the sum of these
exponents through any fixed endpoint $k$. Markov's inequality bounds the
corresponding selected excess sum by $B/\xi$ except on an event of
conditional probability at most $e^{-B}$. A union bound over endpoints, grid
points and both choices of $c_t$ costs at most $2T(T+1)e^{-B}$ per pair.
This bound holds for every completed discovery history. Integrating over
those histories and taking a union bound over the $d$ possible pairs costs
at most
\[
 2dT(T+1)e^{-B}\le\delta/2,
\]
since $d\le HT$. No union over possible values of the discovery time is needed.

For every $t\ge \tau_x$,
$\hP_{t,x,a}/(1+C_{t-1,x,a})\le\eta_x\le1$, hence $1+C_{k,x,a}\le2^T$.
For each endpoint $k$ the grid has a value in
\[
 \left[\frac{1}{2\eta_x(1+C_{k,x,a})},
       \frac{1}{\eta_x(1+C_{k,x,a})}\right].
\]
This value is at most $\Gamma_t$ for every $\tau_x<t\le k$.
Because the event is simultaneous over the grid, this retrospective choice
is valid. Restoring the discovery estimate gives
\[
 \sum_{t=\tau_x}^k \big(\hP_{t,x,a}c_t-P^{\nu_t}(x)\bar c_t\big)
 \le\eta_x+2B\eta_x(1+C_{k,x,a}).
\]
For a unit loss on visits, move the last term to the left and use $2B\eta_x\le1/2$.
This yields $1+C_{k,x,a}\le2+2\eta_x+2\sum_{j=\tau_x}^kP^{\nu_j}(x)$, which
implies~\eqref{eq:count}. For the observed losses, substitute this count bound
and use $\eta_x+6B\eta_x\le2$. Adding the pre-discovery terms can only
decrease the excess. This gives~\eqref{eq:excess}.
\end{proof}

\begin{proof}[Proof of Lemma~\ref{lem:reduction}]
Work on the event of Lemma~\ref{lem:ix}. Since
$\beta_{k+1,x,a}=\eta_x(1+C_{k,x,a})$ for $k\ge\tau_x$ and
$\eta_x\le\eta_*$, \eqref{eq:count} implies~\eqref{eq:counter}.

To prove~\eqref{eq:reduction}, we first account for the rates determined at
different discovery times. Put $S=\sqrt{HdT}$ and
$D_\eta=\sum_{x:\tau_x\le T}A_x/\eta_x$. If an episode increases the total
number of discovered pairs from $u$ to $v>u$, it contributes
$(v-u)/\sqrt v\le2(\sqrt v-\sqrt u)$ to $\sum_{x:\tau_x\le T}A_x/\sqrt{m_x}$.
This telescopes across discovery episodes. Using~\eqref{eq:rate} gives
\begin{equation}\label{eq:tuning}
 D_\eta\le4Bd+2\sqrt B\,S.
\end{equation}
For each discovered pair,
$\hP_{t,x,a}/(1+C_{t-1,x,a})\le\eta_x\le1$ for $t\ge \tau_x$. Apply
$z\le2\log(1+z)$ for $z\in[0,1]$ and~\eqref{eq:count} to obtain
\begin{equation}\label{eq:logsum}
 \sum_{t=\tau_x}^T \frac{\hP_{t,x,a}}{\beta_{t,x,a}}
 =\frac{1}{\eta_x}\sum_{t=\tau_x}^T\frac{\hP_{t,x,a}}{1+C_{t-1,x,a}}
 \le\frac{2}{\eta_x}\log(1+C_{T,x,a})
 \le\frac{2B}{\eta_x},
\end{equation}
where $\log(3+2T)\le B$. By~\eqref{eq:stability}, the total stability
cost is at most $d+BD_\eta$.

Let $Z_t=\sum_{h=1}^H\ell_{t,h}$ be the realized loss. We decompose the
estimation error as
\[
 \ip{q_t-u}{g_t-\hg_t}
 =(\E_t Z_t-Z_t)+(Z_t-\ip{q_t}{\hg_t})+\ip{u}{\hg_t-g_t}.
\]
The second identity
in~\eqref{eq:joint} and~\eqref{eq:logsum} imply
\[
 \sum_t(Z_t-\ip{q_t}{\hg_t})\le2BD_\eta.
\]
Multiply~\eqref{eq:excess} by $u_{x,a}$ and sum over $(x,a)$.
Using $u_{x,a}\le1$ and $\sum_{x\in\X_h}\sum_{a\in\A(x)}u_{x,a}P^{\nu_t}(x)=1$
at each stage gives, simultaneously for all $u\in\Q$,
\[
 \sum_t\ip{u}{\hg_t-g_t}\le2d+4B\eta_*HT\le2d+4\sqrt B\,S.
\]
Undiscovered pairs contribute nonpositive terms to this error.
Finally, $\E_t Z_t=\ip{q_t}{g_t}$ and $0\le Z_t\le H$. By the martingale
bounded differences inequality, except on an event of probability at most
$\delta/2$,
\[
 \sum_t(\ip{q_t}{g_t}-Z_t)\le H\sqrt{2T\log(2/\delta)}\le BS,
\]
using $H\le d$.
Adding the three estimation bounds and the stability bound gives
\begin{align*}
 \sum_{t=1}^T\operatorname{Stab}_t+\sum_{t=1}^T\ip{q_t-u}{g_t-\hg_t}
 &\le 3d+3BD_\eta+4\sqrt B\,S+BS\\
 &\le 15B^2d+11B^{3/2}S,
\end{align*}
where the last inequality uses~\eqref{eq:tuning} and $B\ge1$.
The two events hold together with probability at least $1-\delta$.
\end{proof}

\subsection{Step 3. Cumulative regularization weights}

For $E_j(x)$ defined in Section~\ref{sec:time}, let
$W_j=\sum_{x\in\X_1}E_j(x)$.
By disjointness of the child subtrees and~\eqref{eq:reach},
\begin{equation}\label{eq:flow}
 \sum_{x'\in\Ch(x,a)}E_j(x')\le E_j(x)\quad\text{for every }a,
 \qquad \sum_{j=1}^T W_j\le d+HT.
\end{equation}
Indeed, the roots together count each discovery once and contribute
$H$ per episode through their reach probabilities.

We prove~\eqref{eq:mass} on the event of Lemma~\ref{lem:reduction}.
Fix $k$ and induct backward from the leaves over nodes discovered by $k$. For any $a\in\A(x)$,
apply~\eqref{eq:counter} at $x$ and the induction hypothesis at its
discovered children. Since $\tau_{x'}\ge\tau_x$ for each child and
undiscovered children have zero weight, we obtain
\begin{align*}
 \beta_{k+1,x,a}+\sum_{x'\in\Ch(x,a)}\lambda_{k+1}(x')
 &\le 3\eta_*\left(1+\sum_{j=\tau_x}^k
 \left[P^{\nu_j}(x)+\sum_{x'\in\Ch(x,a)} E_j(x')\right]\right)\\
 &\le 3\eta_*\sum_{j=\tau_x}^k E_j(x).
\end{align*}
The initial $1$ counts the discovery of $x$. The child subtrees
account for at most $(H-h)P^{\nu_j}(x)$ in reach by~\eqref{eq:reach},
leaving one copy of $P^{\nu_j}(x)$ for the local counter.
The argument includes leaves, where the child sum is zero. Taking
the maximum over $a$ in~\eqref{eq:weight} proves~\eqref{eq:mass}.

\subsection{Step 4. Regularization cost along a path}

\begin{lemma}[Cost of the empirical references]\label{lem:references}
Whenever~\eqref{eq:mass} holds, every $u\in\Q$ satisfies
\[
 \Psi_{T+1}(u)
 \le 3\eta_*(1+2\log T)\log(eHAT)\sum_{j=1}^T W_j.
\]
\end{lemma}

\begin{proof}
We first bound the total coefficient of each empirical divergence.
Convexity of KL in its second argument and~\eqref{eq:reference} give
\[
 \KL(\pi^u_x\Vert r_{t,x})\le
 \frac{1}{t-\tau_x+1}\sum_{k=\tau_x}^t\KL(\pi^u_x\Vert f_{k,x}).
\]
Substituting into~\eqref{eq:objective} and grouping by $k$ yields
\begin{equation}\label{eq:spread}
 \Psi_{T+1}(u)
 \le\sum_{k=1}^T\sum_{x:\tau_x\le k}
 u_{\Pa(x)}\KL(\pi^u_x\Vert f_{k,x})\kappa_k(x),
 \qquad
 \kappa_k(x)=\sum_{t=k}^T\frac{\dlambda_t(x)}{t-\tau_x+1}.
\end{equation}
To apply~\eqref{eq:mass}, we need decreasing coefficients on increments
starting at $\tau_x$. For $t<k$ include the earlier increments with
coefficient $1/(k-\tau_x+1)$. This can only increase the sum. Setting
$c_t=1/(\max\{t,k\}-\tau_x+1)$ and using $\lambda_{\tau_x}(x)=0$, we obtain
\begin{align*}
 \kappa_k(x)
 &\le\sum_{t=\tau_x}^T c_t\dlambda_t(x)
 =c_T\lambda_{T+1}(x)+\sum_{t=\tau_x}^{T-1}(c_t-c_{t+1})\lambda_{t+1}(x)\\
 &\le 3\eta_*\sum_{j=\tau_x}^T\frac{E_j(x)}{\max\{j,k\}-\tau_x+1}
 \le 3\eta_*\sum_{j=1}^T\frac{E_j(x)}{1+|j-k|}.
\end{align*}
The first inequality on the second line follows by substituting the prefix
bound and telescoping the coefficients of $E_j(x)$. For the last inequality,
both $j$ and $k$ are at least $\tau_x$, so the denominator is at least
$1+|j-k|$. We then extend the sum by nonnegative terms.

The coefficient $1/(1+|j-k|)$ is now the same at every node.
Fix $j,k$. We next express the sum over nodes as an expectation
over a single path. Specifically, we will show that
\[
 \sum_{x:\tau_x\le k} u_{\Pa(x)} E_j(x)\KL(\pi^u_x\Vert f_{k,x})
 \le W_j\log(eHAT).
\]
When $W_j>0$, choose a root with probabilities $E_j(x)/W_j$. At a node
discovered by $k$, draw $a$ according to $\pi^u_x$ and move to
$x'\in\Ch(x,a)$ with probability $E_j(x')/E_j(x)$, stopping with the remaining
probability. Stop before acting at any undiscovered node.
Equation~\eqref{eq:flow} ensures these probabilities are valid.
Since every ancestor of a discovered node has been discovered, the
probability of acting at $x$ is $u_{\Pa(x)}E_j(x)/W_j$ for $\tau_x\le k$.
Nodes with zero mass are never reached. Thus the left-hand side is bounded
by $W_j$ times the expected sum of $-\log f_{k,x}(a)$ on this path,
using cross entropy to upper bound KL.

Fix a nonempty such path $(x_h,a_h)_{h=1}^m$ and write $N_h=N_{k,x_h}$.
For $h<m$, $N_{k,x_h,a_h}\ge N_{h+1}\ge1$. The last action can have
zero count, but its smoothed numerator is at least $1/(HA)$. Hence
\[
 \prod_{h=1}^m f_{k,x_h}(a_h)
 \ge \frac{1}{HA N_1}\prod_{h=1}^m\frac{N_h}{N_h+1/H}
 \ge \frac{(1+1/H)^{-H}}{HAT}\ge\frac{1}{eHAT}.
\]
The log loss is at most $\log(eHAT)$, also for an empty path.
For $W_j=0$ all terms vanish. Substituting these bounds
into~\eqref{eq:spread} and using
$\sum_{k=1}^T(1+|j-k|)^{-1}\le1+2\log T$ proves the claim.
\end{proof}

\begin{proof}[Proof of Theorem~\ref{thm:upper}]
Work on the event of Lemma~\ref{lem:reduction}, which has probability
at least $1-\delta$. By Step~3, \eqref{eq:mass} holds on this event.
Since $A\le d\le HT$, we have $\log(eHAT)\le B$ and $1+2\log T\le B$.
By Lemma~\ref{lem:references} and~\eqref{eq:flow},
\[
 \Psi_{T+1}(u)\le3\eta_*B^2(d+HT)\le6 B^{3/2}\sqrt{HdT}.
\]
Substituting this bound and~\eqref{eq:reduction} into the decomposition
\eqref{eq:decomp} and maximizing over $u\in\Q$ gives
\[
 R_T\le 15B^2d+17B^{3/2}\sqrt{HdT}.
\]
Finally, $R_T\le HT$ and $\min\{HT,15B^2d\}\le\sqrt{15}\,B\sqrt{HdT}$.
Thus $R_T\le(17+\sqrt{15})B^{3/2}\sqrt{HdT}$, which implies the claim.
\end{proof}

\section{Refined bounds when the action budget forces initial moves}\label{app:sharp}

\paragraph{Regret.}
We prove~\eqref{eq:sharp} without changing the parameters of
Algorithm~\ref{alg:local}. The case $d\ge2H$ follows from
Theorem~\ref{thm:upper} and $R_T\le HT$. Suppose $H\le d<2H$.
Write $d_h=\sum_{x\in\X_h}A_x$. Every pair before stage $H$ has a
successor, and two distinct pairs cannot share one by perfect recall.
Consequently $d_{h+1}\ge d_h$. Since
$\sum_h(d_h-1)=d-H=L$, each of the first $H-L$ stages has exactly
one pair. Indeed, if $d_h\ge2$ for some $h\le H-L$, then
$\sum_k(d_k-1)\ge H-h+1>L$.

All policies have the same realization mass one on these initial pairs.
Their losses cancel in regret, and their action probabilities leave all
subsequent products unchanged. If $L=0$, this proves $R_T=0$.
Otherwise restrict the analysis to the remaining $L$ stages, with
$n=d-H+L=2L$ pairs. The roots of this forest have incoming mass one
and their reach probabilities sum to one. As $R_T\le LT$, we can assume
$n\le LT$, which also implies $d\le HT$.

The backward updates in the restricted forest depend on the initial
stages only through the original parameter choices.
First, because $m_x\le d$ and $d/H\le n/L$,
\[
 \eta_x\le\min\{1/(4B),\sqrt{n/(BLT)}\}.
\]
Every completed discovery episode contains at least $H$ distinct pairs,
so $m_x\ge H$. Summing the rates over the discovered nodes in the forest
therefore gives
\[
 \sum_{x:\tau_x\le T,\ h(x)>H-L}A_x/\eta_x
 \le4Bn+n\sqrt{BT}\le4Bn+2\sqrt{BLnT},
\]
where $h(x)$ is the stage of $x$. This is the analogue of~\eqref{eq:tuning}.
Second, the original smoothing mass $1/H$ incurs a path factor at most
$(1+1/H)^L\le e$. The last numerator is at least $1/(HA)$ as before,
and $\log(eHAT)\le B$.

With these observations, Lemma~\ref{lem:reduction} holds on the restricted
forest with $d,H$ replaced by $n,L$ in the bound, keeping $B$ unchanged.
In detail, the concentration step uses $n$ pairs, the realized suffix
loss is in $[0,L]$, and the sum of the reach contributions over stages
is $L$ for any policy. The remaining depth $H-h+1$ of each node is
unchanged, so the induction proving~\eqref{eq:mass} applies to this
forest. The sum of $W_j$ for the new roots is at most $n+LT$.
Lemma~\ref{lem:references} bounds the restricted comparator cost by
$6B^{3/2}\sqrt{LnT}$. Applying~\eqref{eq:decomp} on the forest and
taking the minimum with $LT$ as in the proof of Theorem~\ref{thm:upper}
proves~\eqref{eq:sharp}.

\paragraph{Self-play.}
For $Z\in\{X,Y\}$ let $L_Z=\min\{H,d_Z-H\}$,
$n_Z=d_Z-H+L_Z$ and define $\cost(d_Z,H)=(d_Z-H)L_Z$.
Applying~\eqref{eq:sharp} to both players with failure parameter
$\delta/2$ yields
\[
 \Gap(\bar\pi,\bar\nu)\le
 24\left(\log\frac{16(HT)^3}{\delta}\right)^{3/2}
 \frac{\sqrt{L_Xn_X}+\sqrt{L_Yn_Y}}{\sqrt T}.
\]
Since $L_Z n_Z\le2\cost(d_Z,H)$, the sufficient episode count scales
as $(\cost(d_X,H)+\cost(d_Y,H))/\eps^2$ up to logarithms for
$0<\eps\le\max\{L_X,L_Y\}$. This matches the action and horizon
dependence in \citet[Theorem~C.2]{fiegel} in the lower bound regime of
Proposition~\ref{prop:lower}. For an explicit sufficient budget, put
\[
 M=\frac{1152(L_Xn_X+L_Yn_Y)}{\eps^2},\qquad
 J_0=\log\frac{16(HM)^3}{\delta},\qquad T=\lceil64M J_0^3\rceil.
\]
In this range $M\ge2304$, so $J_0\ge25$ and
$\log(16(HT)^3/\delta)\le J_0+3\log65+9\log J_0\le4J_0$.
Substitution gives $\Gap(\bar\pi,\bar\nu)\le\eps$ as claimed.
If $L_X=L_Y=0$, every policy pair has gap zero.

\section{Matching lower bounds for regret and sample complexity}

We show that the bounds in Appendix~\ref{app:sharp} are minimax optimal
up to logarithmic factors. We adapt the bandit construction of
\citet[Appendix~C]{fiegel} to cover every $T\ge1$ for regret and
arbitrary randomized output policies for the duality gap.
For a player with $d$ pairs, write $L=\min\{H,d-H\}$ and
$\cost(d,H)=(d-H)L$. We use $L_X$ and $L_Y$ for the corresponding
values of $L$ for the two players.

\begin{proposition}[Lower bounds for regret and sample complexity]\label{prop:lower}
Fix $0<\delta\le1/16$. For any $d>H$, any learning algorithm and any
$T\ge1$, there is a game with $d$ information set and action pairs
for the learner in which, with probability greater than $\delta$,
\[
 R_T\ge\frac18\min\{LT,\sqrt{\cost(d,H)T\log(1/\delta)}\}.
\]
For two players with counts $d_X,d_Y\ge H$ and $0<\eps\le\max(L_X,L_Y)/16$,
any algorithm guaranteeing gap at most $\eps$ with probability $1-\delta$
on all such games requires
\[
 T\ \ge\ \frac{(\cost(d_X,H)+\cost(d_Y,H))\log(1/\delta)}{384\eps^2}.
\]
\end{proposition}

\begin{proof}
Set $K=1+\lfloor(d-H)/L\rfloor\ge2$. After $H-L$ forced moves the player
selects one of $K$ arms. Each arm has a separate forced continuation for the
remaining $L-1$ stages. The count is $H+L(K-1)\le d$.
Any spare actions can duplicate an action at the final stage without changing
the observations or payoffs. If $L=1$ there is no remainder.
The other player can have one forced chain with any extra actions duplicated
at its last stage. Its actions do not affect the game.

At the start of each episode, the environment draws a fresh hidden vector
of independent Bernoulli bits. The initial forced moves have constant loss.
The selected arm's bit is the loss at every one of the final $L$ stages.
Information sets
reveal only the stage and the player's own past actions. Thus the histories
satisfy perfect recall and there is exactly one informative bit per episode,
even if both players' observations are pooled. Deterministic rewards given
the hidden state suffice.

In the null game all means are $1/2$. In game $a$ only the mean for arm $a$
changes to $1/2-\Delta$, where $0<\Delta\le1/4$. Let $\Prb^{(0)}$ and
$\Prb^{(a)}$ denote the laws of the observed interaction in the null game
and game $a$, respectively, including the learner's randomization and
output. Write $\E^{(0)}$ for expectation under $\Prb^{(0)}$ and $M_a$
for the number of selections of arm $a$. With $\mathrm{kl}$
denoting binary relative entropy, the chain rule gives
\[
 \KL(\Prb^{(0)}\Vert\Prb^{(a)})
 =\E^{(0)} M_a\,\mathrm{kl}(1/2,1/2-\Delta)
 \le3\Delta^2\E^{(0)} M_a.
\]
Indeed the binary divergence is $-\frac12\log(1-4\Delta^2)$.
Repeated observations of the same bit add zero conditional divergence.

Let $w$ be any data-dependent distribution on arms and put $B_a=\{w_a\le1/2\}$.
At most one arm can have mass greater than $1/2$, so
$K^{-1}\sum_a\Prb^{(0)}(B_a)\ge1-1/K\ge1/2$.
If every $\Prb^{(a)}(B_a)\le\delta$, applying data processing to $B_a$ gives
\[
 \frac{3\Delta^2T}{K}
 \ge\frac1K\sum_a\KL(\Prb^{(0)}\Vert\Prb^{(a)})
 \ge\tfrac12\log(1/\delta)-\log 2\ge\tfrac14\log(1/\delta).
\]
For regret, take $\Delta=\tfrac14\min\{1,\sqrt{K\log(1/\delta)/T}\}$ and
let $w$ be the average played arm distribution. Then
$3\Delta^2T/K\le(3/16)\log(1/\delta)$, a contradiction. Thus some game $a$ has
$\Prb^{(a)}(B_a)>\delta$. On $B_a$ the regret is
$LT\Delta(1-w_a)\ge LT\Delta/2$. Since $L^2K\ge\cost(d,H)$ this proves
the first statement.

For the equilibrium claim, use the player with larger $d$ as the deciding
player, swapping complementary losses if necessary. Use the arm distribution
of the reported policy as $w$, and take $\Delta=4\eps/L$. The gap on $B_a$
is at least $2\eps$. A uniform success guarantee forces
$\Prb^{(a)}(B_a)\le\delta$ for every $a$, hence
$T\ge K L^2\log(1/\delta)/(192\eps^2)$.
The larger value of $\cost(d,H)$ is at least half the sum, as required.
\end{proof}

\end{document}